\documentclass{article}

\usepackage{PRIMEarxiv}

\usepackage[utf8]{inputenc} 
\usepackage[T1]{fontenc}    
\usepackage{url}            
\usepackage{booktabs}       
\usepackage{amsfonts}       
\usepackage{amsmath}        
\usepackage{nicefrac}       
\usepackage{microtype}      
\usepackage{fancyhdr}       
\usepackage{graphicx}       
\usepackage[flushleft]{threeparttable} 
\usepackage{hyperref}       
\usepackage{cite}

\graphicspath{{media/}}     

\title{Laal: An Architecture for Causally-Grounded Generative Agent Simulation
\thanks{Preprint.}
}

\author{
  Chad R. Evans \\
  Cardiovascular Research Institute\\ 
  Morehouse School of Medicine \\
  Debcyn Technologies, LLC \\
  Atlanta, GA, USA \\
  \And
  Donald Martin Jr. \\
  Global Institute for the Learning Society, PB LLC \\ 
  Oakland, CA, USA \\
}

\begin{document}
\maketitle

\begin{abstract}
We introduce Laal, an architecture that couples validated system dynamics (SD) models with large language model (LLM) generative agents through a bidirectional interface. Laal is the implementation of an LLM-SD hybrid architecture in which SD model state constrains what agents perceive and which actions are feasible, while aggregated agent behavior drives SD flows, with information exchanged in both directions at every simulation time step. The architecture addresses the critical 'system-blindness' gap in agent evaluation: assessing generative models on static datasets rather than in dynamic environments where decisions produce cascading downstream consequences. Laal resolves this by grounding and evaluating agents within validated system dynamics models that supply the formal temporal, structural, and causal constraints such environments require. We describe the architecture, a runtime equation engine (the SD Bridge), a five-module agent system,  and condensed context summaries for long-horizon simulation. We validate the architecture on the Beer Distribution Game, the canonical structural-validation case in system dynamics. Across twenty 52-week runs Laal reproduces the bullwhip effect, in which agent behavior generates increasingly large order swings upstream. Supplying agents with an explicit statement of the game's canonical role theory amplified that behavior further while leaving almost no trace in the agents' written reasoning. The runs surface a failure mode we term coordinated rational shutdown (a sustained period in which at least three supply-chain stages simultaneously place zero orders for most of the remaining simulation horizon), and show that LLM agents that explicitly verbalize the bullwhip hazard produce it anyway. We highlight empirical evidence that domain vocabulary in traces does not entail structural awareness in behavior. 
\end{abstract}


\section{Introduction}
The simulation of complex social systems has long been divided between two paradigms. System dynamics (SD) modeling captures the feedback loop structures that drive population-level trajectories but produces aggregate behavior without individual heterogeneity or narrative richness\cite{forrester1961industrial,sterman2000business,rahmandad2008heterogeneity}. Agent-based modeling (ABM) captures individual variation and emergent collective behavior but has typically used rule-based agents that lack the contextual reasoning and communicative capacity of real humans\cite{epstein1996growing,epstein2006generative}. Prior bidirectional hybrid SD-ABM architectures have aggregated individual agent actions into SD flows, but have relied on rule-based agents rather than generative language models.

Recent advances in large language models have introduced a third paradigm: generative agents with persistent memory, reflection, and planning capacity, producing naturalistic language that expresses individual experience\cite{park2023generative}. A growing literature evaluates language models as stand-ins for human subjects and populations directly\cite{argyle2023out,horton2023large,aher2023using}, with active debate about where such substitution is valid\cite{dillion2023can}. Platforms such as OASIS\cite{yang2024oasis} have demonstrated that LLM agents can simulate social dynamics at scale, and successors push population scale to millions and even a billion agents, typically by distilling LLM behavior into lightweight surrogates over synthetic networks\cite{piao2025agentsociety,guan2026modeling}. These platforms share a fundamental limitation: their agents operate without validated causal structure. When an OASIS agent decides to follow another agent, the behavior emerges from LLM reasoning alone. There is no validated temporal-causal structure constraining which actions are temporally and structurally feasible, and no formal mechanism ensuring that collective behavior reproduces known historical behavior-over-time patterns.

Luo et al.\cite{luo2026clinical} have recently articulated the impact of this gap when evaluating and benchmarking LLMs for real-world clinical applications, proposing a clinical environment simulator framework for dynamic AI evaluation. They argue that LLM agent evaluation must be grounded in dynamic simulation environments that capture evolving constraints and cascading effects of decisions. They specifically call for discrete event simulation that maintains dynamic state variables. While their framework poses the architectural question, it does not offer an implementation for the decision-making component. Laal provides such an implementation. Laal builds on earlier approaches to coupling generative agents with mechanistic simulation models. Its contribution is an interface for coupling LLM agents with explicit SD models, designed for reuse across models and evaluated here through reproduction of the Beer Distribution Game's published behavioral reference mode and a controlled test of role-specific causal beliefs.

This paper makes two contributions. First, we describe the Laal architecture in detail (Section 3), a bidirectional SD and LLM agent coupling protocol, the SD Bridge for parsing explicit model specifications into a runtime equation engine, the five-module agent system, condensed context summaries, the orchestration layer and semantic memory backend, and the no-Python research workbench. Second, we validate a core element of the architecture on the Beer Distribution Game (Section 4), including a controlled test of whether supplying explicit causal beliefs changes agent behavior.

\section{Related Work}

\subsection{\textbf{The Causally-grounded Simulation Problem}}
Luo et al.\cite{luo2026clinical} document what static dataset evaluation misses for clinical LLM agents: performance on fixed benchmarks does not predict behavior in settings where decisions unfold over time and actions have downstream consequences. Their proposed remedy is simulation-based evaluation in dynamic environments. Their architecture does not explicitly name system dynamics simulation as a key element; their simulator grounds dynamics at the level of individual clinical workflows. But the requirement they establish, decision-consequential environments with credible dynamics, is exactly what a validated SD model can supply. This approach differs from distribution based causal inference, which estimates causal relationships or effects from observed data under specific assumptions. SD simulation models represent hypothesized mechanisms through equations and evaluate the trajectories those mechanisms generate. Both approaches require empirical validation, but they answer different questions.

\subsection{\textbf{System dynamics for health and policy}}
System dynamics modeling has been applied to public health systems since Forrester’s foundational work\cite{forrester1961industrial}, with applications ranging from chronic disease management\cite{homer2006system,jones2006understanding} to substance use \cite{apostolopoulos2018moving} and food systems\cite{gerritsen2020community}. Community-Based System Dynamics (CBSD) extends traditional SD by positioning community members as co-modelers of the systems they inhabit\cite{hovmand2014community}. The field carries a mature validation tradition of structured confidence tests and behavior reproduction criteria\cite{forrester1980tests,barlas1996formal}. SD models produce aggregate behavior without individual variation: two simulated populations with identical initial stock values produce identical trajectories.

\subsection{\textbf{LLM agents and their failure modes}}
Park et al.\cite{park2023generative} demonstrated that LLM-powered agents with persistent memory, reflection, and planning can produce believable individual behavior in simulated environments. Subsequent work has scaled this approach. These platforms have also surfaced systematic failure modes that limit validity for policy applications: behavioral drift over extended runs, hallucination of actions inconsistent with simulated world state, sycophantic alignment with prior responses, and herd dynamics in which LLM agents converge toward consensus more aggressively than human populations\cite{ji2023survey,shanahan2023role}. These failure modes are particularly damaging in policy-relevant simulation, where the legitimacy of conclusions depends on agent behavior being interpretable as plausible human behavior in a structurally valid environment.

\subsection{\textbf{The Beer Distribution Game}}
The Beer Distribution Game\cite{sterman1989modeling} is the canonical structural-validation case in system dynamics. Four serial inventory stages (Retailer, Wholesaler, Distributor, Factory) each receive orders from a downstream stage and place orders to an upstream supplier, subject to a multi-week delivery delay. Customer demand is a step from 4 to 8 cases per week at week 4. Each stage observes only its own state. The empirical signature the game is expected to reproduce is the supply chain bullwhip effect in which small shifts in purchase behavior result in progressively larger swings in production and warehouse stocking behavior. In other words, variance in orders amplifies monotonically upstream\cite{sterman1989modeling,lee1997information,croson2006behavioral}. In system dynamics, a reference mode is the characteristic behavior-over-time pattern that a model is expected to reproduce. The Beer Game is the natural first validation case for any hybrid SD–agent architecture because it is informationally constrained by construction, exercises a well-characterized reference mode with known magnitudes, and provides well defined falsification criteria.

\subsection{\textbf{Hybrid SD-agent approaches}}
Several projects have explored combining SD with agent-based methods. The closest prior work to Laal is SDGym\cite{klu2023sdgym}, which builds custom reinforcement-learning environments directly from SD simulation models through a low-code interface over the OpenAI Gym framework, with PySD and BPTK-Py as interchangeable simulation backends. SDGym shares Laal's core premise, that validated SD models are an underused source of causal structure for grounding machine-learning agents. SDGym also shares its intellectual lineage in Community-Based System Dynamics\cite{hovmand2014community,martin2020participatory}, where participatory model construction is what makes the resulting structure worth grounding agents in. The two systems diverge in objective and, consequently, in architecture. SDGym treats the SD model as an environment to be optimized: an RL agent searches for intervention policies that maximize a specified reward, demonstrated by training a D4PG agent to increase electric-vehicle share in a Norwegian adoption model. Laal treats the SD model as an environment to be inhabited rather than optimized against: agents receive plain-language descriptions of model state written from their own vantage point, and the evaluative question is whether their aggregate behaviour reproduces known reference modes, not whether it outperforms a baseline.

This difference has a concrete architectural signature in the action space. SDGym restricts agent inputs to constant converters and deliberately excludes flows and functions, on the grounds that letting an agent perturb the dynamics themselves destabilizes learning. Laal's behavior aggregation does the opposite by design: agent actions map into flow adjustments, because the object of study is how individual decisions accumulate into system behavior rather than how an agent learns against fixed dynamics. Both choices are correct for their respective aims. 

The coupling can also run in the other direction: Kuhlberg et al.\cite{kuhlberg2023advancing} embed a diagnostic algorithm's performance as an endogenous stock inside a community-built SD model of the healthcare system that generates its training data, showing how trust and collective memory of harm impact the data available to the algorithm. Laal inverts that arrangement, placing generative agents inside validated models of such systems rather than modeling an algorithm inside the social system. 

Ghaffarzadegan et al.\cite{ghaffarzadegan2024generative} introduced generative agent-based modeling, coupling LLM-driven decisions with mechanistic models of social interactions. Model state informs agent decisions, which in turn affect subsequent system behavior. More recently, Aoki et al. \cite{aoki2026agents} coupled an LLM policymaker to an SEIR epidemic model. The agent observes simulated infection data and adjusts business restrictions that influence subsequent transmission. Although this creates bidirectional feedback, the LLM functions as a policy controller acting on an intervention lever rather than representing an operational actor whose decisions generate the modeled system's routine flows. Laal takes a different approach by representing decision-makers within the system itself. In the Beer Game, agents' role-specific ordering decisions directly influence stock-flow dynamics and the conditions they subsequently experience. The distinction is therefore not whether feedback operates in both directions, but how generative agents participate in producing the system's behavior.

Strohhecker et al. \cite{strohhecker2026llm} examined LLM agents controlling a two-stock production system, comparing their performance with human decision-makers and a benchmark heuristic. Together, these studies establish relevant precedents for LLM decision-making within dynamic simulation environments.

Laal builds on this work with an interface between generative agents and explicit SD stock-flow models that is designed for reuse. The architecture specifies role-specific perceptions, action constraints, and mappings from agent decisions to model flows. The present study evaluates the resulting collective behavior against the Beer Distribution Game reference mode and tests the effects of supplying agents with explicit causal beliefs. Kleiman et al.\cite{kleiman2025simulation} use an LLM to modify simulation inputs, run scenarios, and interpret results. The LLM does not operate as an endogenous agent within the simulated population or provide per time step behavioral feedback to the model's flows. In Laal, agents act within the simulation, and their decisions change its dynamics.

Other integrations of SD with agent-based elements have generally used rule-based agents\cite{swinerd2012design}. Machine-learning agents have also been applied to the Beer Game directly. Oroojlooyjadid et al.\cite{oroojlooyjadid2022deep} train a deep Q-network to play the game, obtaining near-optimal costs alongside rational co-players and outperforming base-stock policies alongside human-like ones. Most recently, Long et al.\cite{long2026reliability} evaluated LLM agents in the Beer Game against human-player cohorts, finding that optimized reasoning models reduce supply-chain costs by up to 67\% relative to human teams, while identifying an "agent bullwhip" of run-to-run decision instability. These lines of work share our testbed but pursue the inverse objective: they ask whether agents can outperform humans at the task, whereas we ask whether structurally constrained agents reproduce human behavioral dynamics, the property policy-relevant simulation requires. Notably, cost-optimized agents that beat human benchmarks are, by construction, not behaviorally valid simulations of human decision-makers.

\subsection{\textbf{Positioning}}
The systems reviewed above can be organized along two axes. The Y-axis is agent depth from scripted, or distilled decision rules at the low end to full generative agents with memory, reflection, and planning at the higher end. The X-axis is environment grounding from synthetic, or authored worlds at low end to empirically validated causal worlds at the high end. Reinforcement learning couplings such as SDGym sit in the validated-environment, thin-agent quadrant: the model is real, but the agent is a policy. Population-scale platforms such as OASIS and its successors occupy the deep-population, synthetic-environment region: large populations of generative agents interact through structured social graphs, recommendation systems, and platform mechanics, but those environments are not themselves empirically validated causal models of the social systems being represented. Generative-agent worlds in the Park et al. lineage\cite{park2023generative,park2024generative} sit in the deep-agent, authored-world quadrant: rich individuals, invented environments. Recent work has begun to combine generative decision-making with mechanistic, feedback-rich environments. These approaches differ in how they represent model structure, agent roles, and the evaluation of simulated behavior. Laal occupies this area with an emphasis on explicit SD stock-flow models, reusable coupling mechanisms, and behavioral evaluation against published reference modes.

\begin{figure}[htbp]
    \centering
    \includegraphics[width=0.88\textwidth]{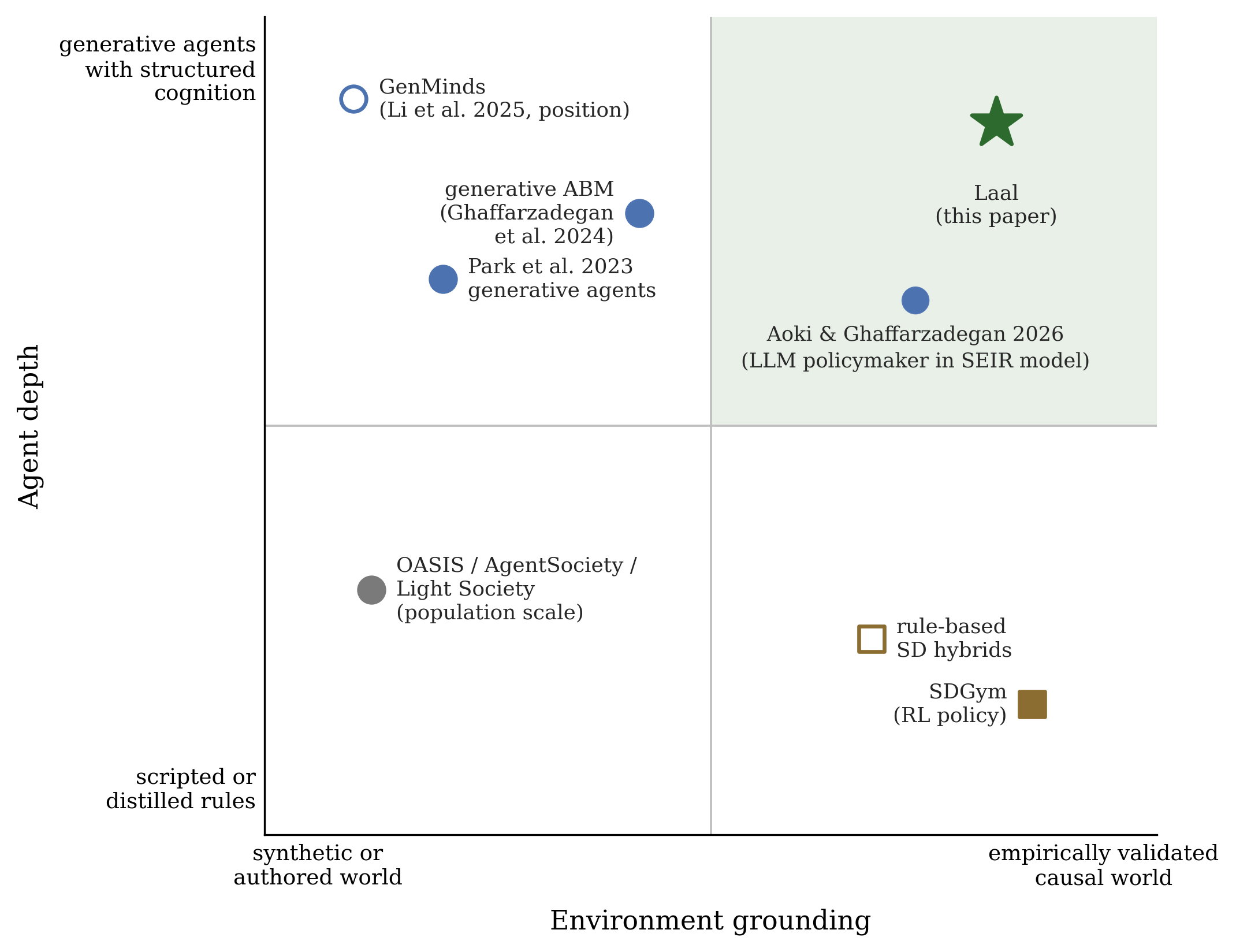}
    \caption{Taxonomy of LLM-based social simulation across two axes. Environment grounding runs from synthetic or authored worlds to empirically validated causal worlds; agent depth runs from scripted or distilled decision rules to generative agents with structured cognition. Open markers denote position papers or design classes; filled markers denote implemented systems. Reinforcement learning couplings such as SDGym pair validated models with thin policy agents. Population-scale platforms pair large distilled-agent populations with synthetic environments. The generative-agent lineage deepens agents inside authored worlds, and generative agent-based modeling embeds them in feedback-structured models. Aoki and Ghaffarzadegan couple an LLM policymaker to an epidemic model; their approach and Laal share the shaded region but differ in agent design and evaluation objectives.}
    \label{fig:taxonomy}
\end{figure}

\section{The Laal Architecture}

\subsection{\textbf{\textbf{Architecture overview}}}
Laal consists of two coupled layers. The SD layer runs a validated system dynamics model that advances in discrete time steps, producing stock values, flow rates, and auxiliary variables at each step. The agent layer maintains one or more generative agents, each with a persistent identity, memory stream, set of causal beliefs, and planning capacity. The layers are linked through two coupled interfaces: the perception pipeline (SD → agents) and the behavior aggregation protocol (agents → SD) (Figure 2).

\begin{figure}[htbp]
    \centering
    \includegraphics[width=\textwidth]{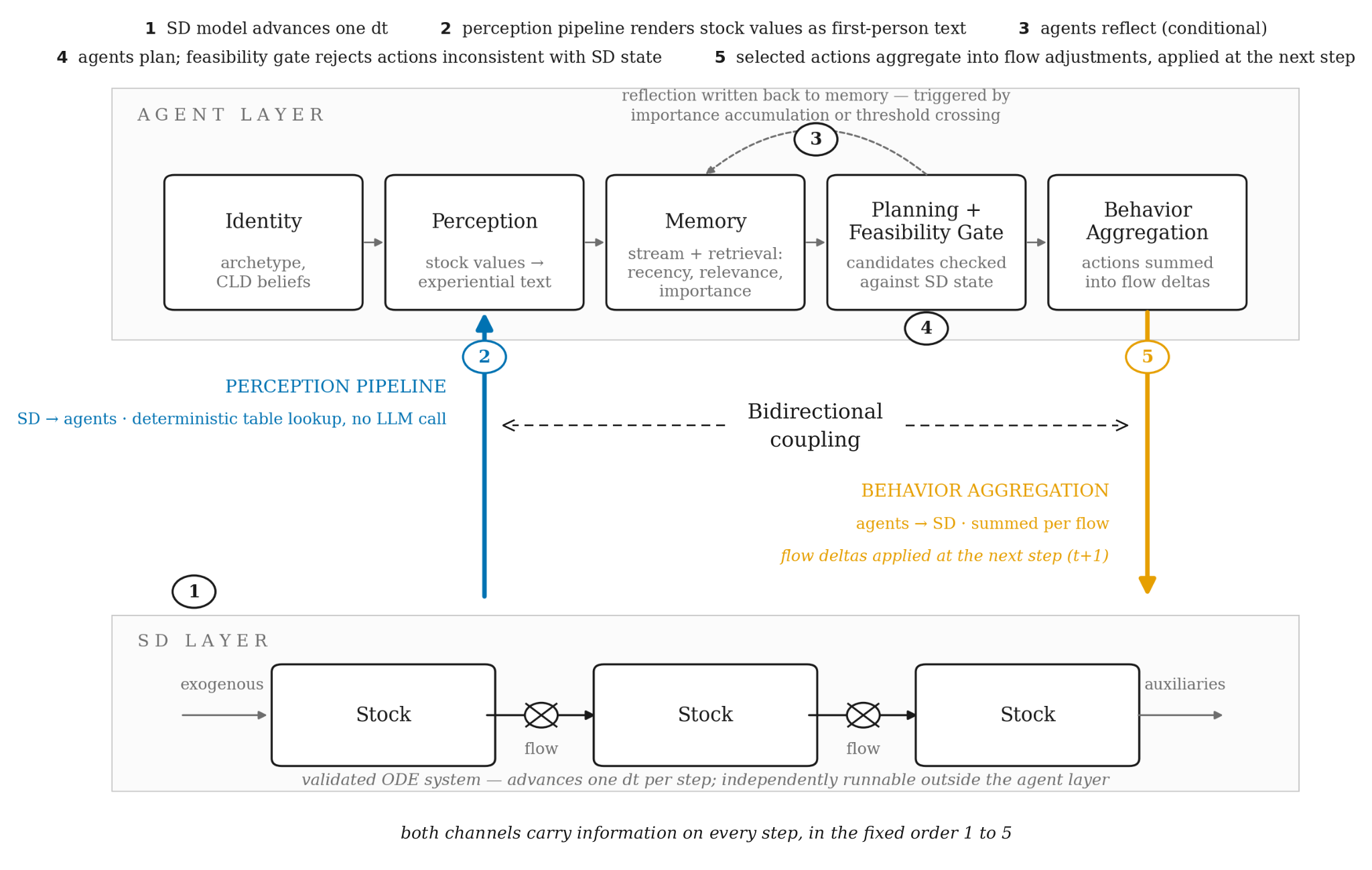}
    \caption{The Laal architecture. A validated system dynamics model (bottom) and generative agents (top) coupled through two per-step channels: the perception pipeline translates stock values into first-person experiential state, and behavior aggregation maps feasibility-gated agent actions into flow adjustments applied at the next SD step. The five-operation simulation loop is shown left to right.}
    \label{fig:architecture}
\end{figure}

The simulation loop at each time step performs five operations sequentially. First, the SD model advances by one dt, producing updated stock and flow values. Second, the perception pipeline translates stock values into first-person experiential descriptions for each agent. Third, agents optionally reflect, triggered by importance accumulation or threshold crossings. Fourth, agents plan actions, with each candidate action checked against feasibility rules that reference current SD state. Fifth, selected actions are aggregated into flow adjustments that are applied at the next SD step. Both the SD and agent layers see the most recent state of the other at every step. The SD runtime and the agent system exchange information at each simulation step, but agents receive only the variables exposed by their role-specific perception maps. The coupling is therefore bidirectional at the time-step level: each step carries information in both directions; model state into agent perception, and agent actions into the flow adjustments that shape the next step’s state, rather than a one-way pipeline from model to agents.

\subsection{\textbf{\textbf{The SD Layer: Model Specification and Runtime Equation Engine}}}
Laal accepts SD models as structured equation specifications (stocks, flows, auxiliaries, and constants) that are parsed at runtime into the platform’s internal representation and advanced by a dynamic equation engine. Stocks, flows, and auxiliaries are mapped to an executable specification, with explicit delay structures represented as multi-stage chains where the source model requires them. The engine evaluates the model’s equations stepwise under agent influence, so that aggregated agent behavior adjusts specified flows at each step while the model’s stock-flow accounting is preserved.

The architectural commitment is that Laal runs an explicit, inspectable SD model specified to match a target structure, rather than embedding the dynamics in opaque procedural code. This separation of the model specification from the engine is what allows a validated model structure to be reproduced faithfully and run under bidirectional agent coupling. The validation reported here used a hand-constructed structured equation specification. Direct import of standard SD interchange formats (Stella's .stmx, the open .xmile standard, and Vensim's .mdl) has since been implemented. Specifications are authored as structured sets of stocks, flows, auxiliaries, and parameters, with equations expressed as parseable strings. For the validations in this paper they were hand-constructed from published model documentation and checked against published behavior.

\subsection{\textbf{\textbf{The Agent Layer}}}
Each Laal agent has five components: Identity, Perception, Memory, Planning and Feasibility Gate and Behavior Aggregation.

\textbf{Identity} consists of fixed characteristics: name, archetype, biographical background, personality traits, speech style, and beliefs. Beliefs are the agent’s mental model of how the world works, expressed as directed causal claims with polarity and narrative justification. Beliefs are authored per environment and labeled by production method.  In the primary validation, agents receive no explicit causal beliefs by design (Section 4.2). Section 4.5 evaluates the effect of adding synthetic role-level causal beliefs derived from published descriptions of the Beer Game. The Retailer belief set is reproduced verbatim in Appendix A, together with its provenance and construction procedure.

\textbf{Perception pipeline} is a deterministic translation from numerical stock values to first-person experiential language. For each stock, perception map entries define the text that an agent perceives when the stock falls within a given range. No LLM call is required for perception; the pipeline is purely table-driven. The perception maps are environment-specific but use the same pipeline architecture across all Laal deployments.

\textbf{Memory stream} is a time-indexed list of observations, reflections, and plans stored with importance scores and vector embeddings. Memories accumulate over the simulation run and support three retrieval modes (recency, relevance, importance) implemented over the semantic memory layer described in Section 3.3.2

\textbf{Planning with feasibility gate} generates candidate actions by prompting the LLM with the agent’s identity, current perception, retrieved memories, recent reflections, and causal beliefs. Each candidate action is checked against feasibility rules (Section 3.3.1).

\textbf{Behavior aggregation} maps individual agent actions to SD flow adjustments using a behavior-flow mapping table after all agents have selected feasible actions. When multiple agents act simultaneously, their adjustments are summed per flow. This is the channel through which agent behavior collectively reshapes the system that agents will perceive in the next time step.

\subsubsection{\textbf{\textbf{Feasibility Gate}}}
Each candidate action is checked against feasibility rules: constraints specifying which SD stock values must satisfy a threshold for the action to be possible. The feasibility gate is the primary mechanism by which the SD model constrains agent behavior. Without it, agents could propose actions inconsistent with the world state. Feasibility gate triggers are logged as observable events for post-hoc analysis.

Feasibility operates in two layers. In the Beer Game, for example, a stage cannot ship more cases than are available to ship, and unfulfilled orders accumulate as a backlog. These constraints arise from the stock-flow structure rather than from an agent's reasoning. The gate adds action-level feasibility: each role carries a finite action repertoire, and each action carries state conditions that reference current stock values. A planned action that fails its check is rejected or, for a numeric action, clamped to the permitted range. The intervention is logged. The agent is not separately notified, but encounters the consequence through its next perception, much as real actors discover infeasibility. Every intervention is auditable in the run record.

\subsubsection{\textbf{\textbf{Implementation Infrastructure}}}
Three components support the agent module at scale.

\textbf{Condensed context summaries} address the problem that long-horizon simulations produce more perception-memory cycles than fit in any LLM context window. At configurable intervals (typically end of each simulated decade or phase), an LLM-driven compression step produces a narrative summary of the agent’s recent experience, retaining causally salient events and reflections while compressing routine observations. Summaries are stored in the memory stream with high importance scores so they remain retrievable. This supports decade- to century-scale simulation horizons without context bloat.

\textbf{Orchestration and semantic memory.} The agent system requires typed message passing between modules, deterministic state transitions, multi-agent coordination, and a semantic memory layer supporting three retrieval modes (recency, relevance, importance) over arbitrary-size memory streams. The semantic memory must interoperate with conventional relational records (agent identities, simulation configurations, time-stamped trajectory logs) in a transactional store. Laal specifies required capabilities, not particular tools. Any storage and orchestration stack that provides these functions (durable per-step records of memories, configurations, and trajectories) satisfies the architecture. 

\textbf{Research workbench.} A no-Python interface allows researchers without programming expertise to configure simulations, run scenarios, inspect agent decisions, query agents at arbitrary time points, and export results. The workbench exposes the model parameters, perception maps, feasibility rules, behavior aggregations, and agent profiles as editable artifacts with version history.

\subsection{\textbf{\textbf{Bidirectional SD-agent Coupling}}}
The bidirectional coupling protocol is the central architectural commitment of Laal. The SD model is the source of truth for what is structurally possible in the simulated world. The action space itself is defined per environment and per role where an environment contains multiple roles, each with a finite action repertoire. The feasibility gate then filters that repertoire against the current SD state, so the effective action space is state-dependent by construction.  Agents are the source of richness for how individuals experience and respond to structural conditions. Laal couples the two layers in both directions. The SD model supplies the state variables from which each agent's local observations are constructed, while the agent's permitted actions are defined by the environment and its feasibility rules. In the other direction, agent decisions change specified SD flow inputs and affect subsequent model states. The SD layer limits inconsistencies in modeled quantities, but it cannot prevent agents from forming incorrect beliefs about parts of the system they cannot observe.

Consider an illustrative example from the Beer Game validation environment. A Wholesaler observes its local inventory, backlog, incoming shipments, and recent ordering history, but not the internal state of other stages. Suppose the agent proposes an order of 120 cases. The feasibility gate checks this proposed action against the permitted range of 0 to 100, places an order of 100, and logs the intervention. The order then enters the SD model's delay structure, and the agent observes subsequent inventory and backlog changes through its next local perception. This example illustrates how the feasibility gate constrains an agent's action while the model determines its consequences.

\section{Beer Game Validation}

\subsection{\textbf{\textbf{Rationale}}}
The Beer Distribution Game\cite{sterman1989modeling} is a canonical experimental framework for supply-chain decision behavior, with four decades of documented human-player results\cite{croson2006behavioral}. Human players reliably produce the bullwhip effect, and its size has been measured across many experiments in both human-player data and SD theory\cite{sterman1989modeling,lee1997information,croson2006behavioral}. We select the Beer Game as the initial validation testbed for Laal because it combines explicit stock-flow dynamics, multi-week delivery lags, and locally informed decision-makers in a setting with known structure and four decades of human data. The game provides a rigorous falsification criterion: if the bidirectionally coupled system produces flat ordering patterns or random noise rather than upstream variance amplification, the coupling architecture would have failed its first test. Reproducing this canonical order amplification reference mode is the foundational benchmark required before deploying Laal in open-ended policy environments.

\subsection{\textbf{\textbf{Setup and Methodology}}}
\textbf{Task Environment  and Roles.} The Beer Game simulates a four-stage linear supply chain consisting of a Retailer, Wholesaler, Distributor, and Factory. Each week, customer demand arrives at the Retailer (stepping from 4 to 8 cases/week at week 4). Each stage fills downstream orders from local inventory, incurs holding costs (\$0.50/case/week) or backlog penalties (\$1.00/case/week), and places a replenishment order to its immediate upstream supplier subject to delivery delays (a two-week shipping delay and a two-week production/order delay). Each stage observes only its own local state; no stage can observe inventory, backlogs, or order decisions elsewhere in the chain.

In Laal, four autonomous agents represent the decision-makers at each stage. At each weekly time step, each agent emits a single non-negative integer order that drives the flows and stocks of the underlying model. Agent identities are deliberately minimal: role title, operational goal, and immediate supply-chain partners, with no personality traits, behavioral heuristics, or pre-programmed biases. This minimal initialization serves as a validation guardrail to ensure that emergent dynamics arise strictly from the structural delays and local information constraints rather than prompt engineering.

\textbf{System Dynamics Layer.} The System Dynamics layer is an explicit SD model specified to match the published Beer Game structure. The SD model is executed with Laal’s runtime equation engine and coupled bidirectionally with LLM agents. Each delay stage is represented explicitly as a third-order chain in the SD layer. Laal's Beer Game specification includes an optional anchor-and-adjust ordering heuristic based on the decision rule Sterman\cite{sterman1989modeling} estimated from human play. We deactivate this heuristic (heuristic\_active = 0.0) so that the recorded ordering decisions originate from the generative agents rather than the optional ordering rule. The agent’s parsed order is the sole driver injected into the relevant flow adjustment at each one-week step.

\begin{figure}[htbp]
    \centering
    \includegraphics[width=\textwidth]{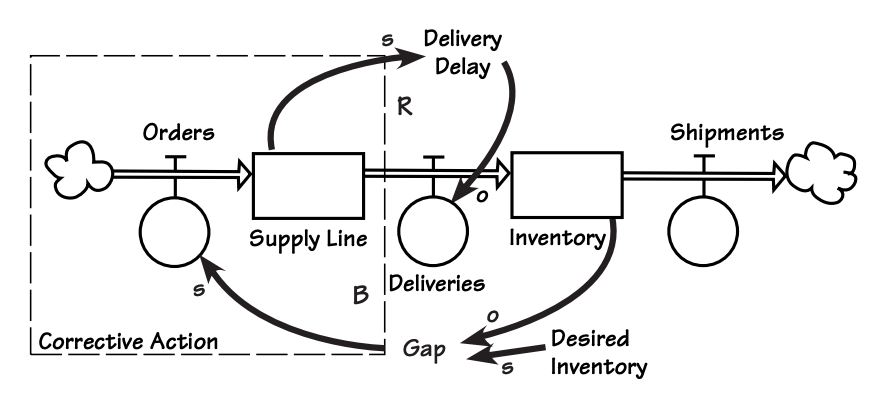}
    \caption{\textbf{Stock-and-flow representation of the Beer Distribution Game.} The diagram illustrates how orders, supply-line delays, inventory, and shipments interact through reinforcing and balancing feedback. The rectangles  are stocks (inventory and supply lines). The white arrow crossed by the circle connected to T shape are flows (orders, shipments). The thick black arrows are causal links between factors. An "O" next to the arrowhead of a causal link indicates that the factor being pointed to changes in the \textit{opposite }direction of the factor that influences it, all things being equal. An "S" next to the arrowhead of a causal link indicates that the factor being pointed to changes in the \textit{same} direction of the factor that influences it, all things being equal. The letters "R"  and "B" indicate \textit{reinforcing} and \textit{balancing} feedback loops, respectively. Laal builds on this stock-management structure by coupling LLM decision-makers to the ordering process. Source: \cite{kim1994systems}, \textit{Systems Thinking Tools: A User's Reference Guide}, p. 33; based on the Beer Game dynamics described by Sterman (1989, 2000).}
    \label{fig:beer-game-sfd}
\end{figure}

\textbf{The Agent Layer.} We leverage two versions of Claude to implement the agent layer. We run five replications each (n = 10 runs total) on Claude Sonnet 4.6 (claude-sonnet-4-6) and Claude Opus 4.6 (claude-opus-4-6)\cite{anthropic2026claude}. Each LLM call used a sampling temperature of 0.7. Because the Anthropic Messages API does not expose a deterministic seed parameter at the time of writing, replication-level variation arises from sampling stochasticity. All non-LLM inputs and state transitions are deterministic given prior sampled actions.

\textbf{Perception.} At each weekly step each agent receives a structured perception containing only: current on-hand inventory, current backlog, orders received this week from the downstream stage, shipments received from the upstream stage, the agent’s own last four orders, and the agent’s own last four inventory levels. No state from peer stages is ever revealed. Histories were pre-filled with the steady-state values (4 cases/week of orders, 12 cases of inventory) for the four windows preceding week 1, matching the briefing given to human Beer Game players.

\textbf{Action.} Each agent emits a single non-negative integer (cases to order from the upstream supplier this week) after producing a free-form natural-language decision rationale. A feasibility gate intercepts orders that violate the action space (negative or exceeding a 100-case ceiling); when triggered, the parsed value is clamped and the event is logged.

\textbf{Horizon.} 52 weeks. Each run consists of 208 LLM calls (52 weeks × 4 agents).

\textbf{Metrics.} Per-stage variance of orders, variance amplification ratio (stage variance divided by retailer variance), peak orders, and collapse-pattern indicators are computed over the full 52-week window. Model-generated decision rationales and parsed actions are logged for all calls. Variance amplification is a standard quantitative measure of the bullwhip effect in the analytical and experimental supply chain literature\cite{lee1997information,croson2006behavioral}, and per-stage variance ratios are the form reported in human-player studies. Shutdown onset was defined as the first week in which at least three of the four stages placed zero orders, provided that at least 90\% of weeks from that point through week 52 also met this condition. Shutdown duration was measured as the number of qualifying weeks from onset through week 52. This definition was specified after the simulation runs were completed and before the recomputation reported here. Under the simpler criterion of the first week with at least three stages placing zero orders, one baseline Opus run registered a transient event at week 5. The other nineteen runs had identical onset values under both definitions.

\subsection{\textbf{\textbf{Results}}}
\textbf{Finding 1: Bullwhip amplification is reproduced in 10/10 runs.}

Variance of orders amplifies monotonically upstream across every replication of both models (Figure 3). Mean amplification ratios are reported in Table 1

\begin{table}[htbp]
\centering
\caption{Variance amplification ratios (mean $\pm$ standard deviation across 5 replications per model).}
\label{tab:variance_amplification}
\begin{tabular}{lccccc}
\toprule
\textbf{Stage} & \textbf{Sonnet 4.6} & \textbf{Opus 4.6} & $\boldsymbol{\Delta}$ & \textbf{Sterman (1989)} & \textbf{Croson \& Donohue (2006)} \\
\midrule
Retailer    & 1.00            & 1.00            & ---     & 1.00 & 1.00 \\
Wholesaler  & $4.59 \pm 0.78$ & $4.88 \pm 0.59$ & $+0.29$ & 1.77 & 1.73 \\
Distributor & $12.90 \pm 3.74$& $12.88 \pm 2.56$& $-0.02$ & 3.47 & 3.65 \\
Factory     & $16.85 \pm 4.35$& $17.76 \pm 3.37$& $+0.91$ & 5.55 & 5.40 \\
\bottomrule
\end{tabular}
Human-player columns are cumulative products of the stage-to-stage variance ratios reported by Croson and Donohue for their own baseline (1.73, 2.11, 1.48) and as they recomputed them from Sterman  (1.77, 1.96, 1.60). Croson and Donohue label the fourth stage manufacturer. Their table of average variances implies 4.46 at the Distributor; the two derivations agree at the Retailer and the Factory. Laal values are means of per-run ratios.
\end{table}

All $\Delta$ values fall within one standard deviation of the within-model variability. All ten baseline runs reproduce monotonic upstream amplification, but their magnitudes exceed the published human-player benchmarks\cite{sterman1989modeling,croson2006behavioral}. Croson and Donohue report factory-to-retailer amplification of approximately 5.40 based on ratios of average stage variances, while their corresponding calculation from Sterman (1989) yields approximately 5.55. Laal's mean factory amplification is 16.85 under Sonnet and 17.76 under Opus. These results indicate stronger measured amplification in the tested Laal configurations, although differences in experimental protocols and aggregation methods prevent a direct behavioral-equivalence comparison. In three of the ten runs, all Opus replications, raw Factory orders exceeded the 100-case action ceiling (peak raw values of 105 to 110) and were capped at 100 by the feasibility gate. Because gate clamping alters both the current order and subsequent inventory trajectories, uncapped counterfactual magnitudes for those three runs remain to be measured. In the remaining seven runs no order exceeded the ceiling and the ratios are unaffected. Section 4.4 reports amplification separately for runs with and without capped orders.

\textbf{Finding 2: Coordinated rational shutdown occurs in 10/10 runs.}

After the buildup phase, every run terminates in a coordinated zero-ordering regime (Figure 3) in which three or four stages simultaneously place zero orders for an extended period. Across the 10 runs, the median shutdown onset is week 30.5 (Sonnet 33, Opus 28). The median duration of the shutdown is 22.5 weeks (range 18 to 25 weeks). Final-week Distributor inventory is in the range 278 to 431 cases against a steady-state target of approximately 12 cases.

\begin{figure}[htbp]
    \centering
    \includegraphics[width=0.95\textwidth]{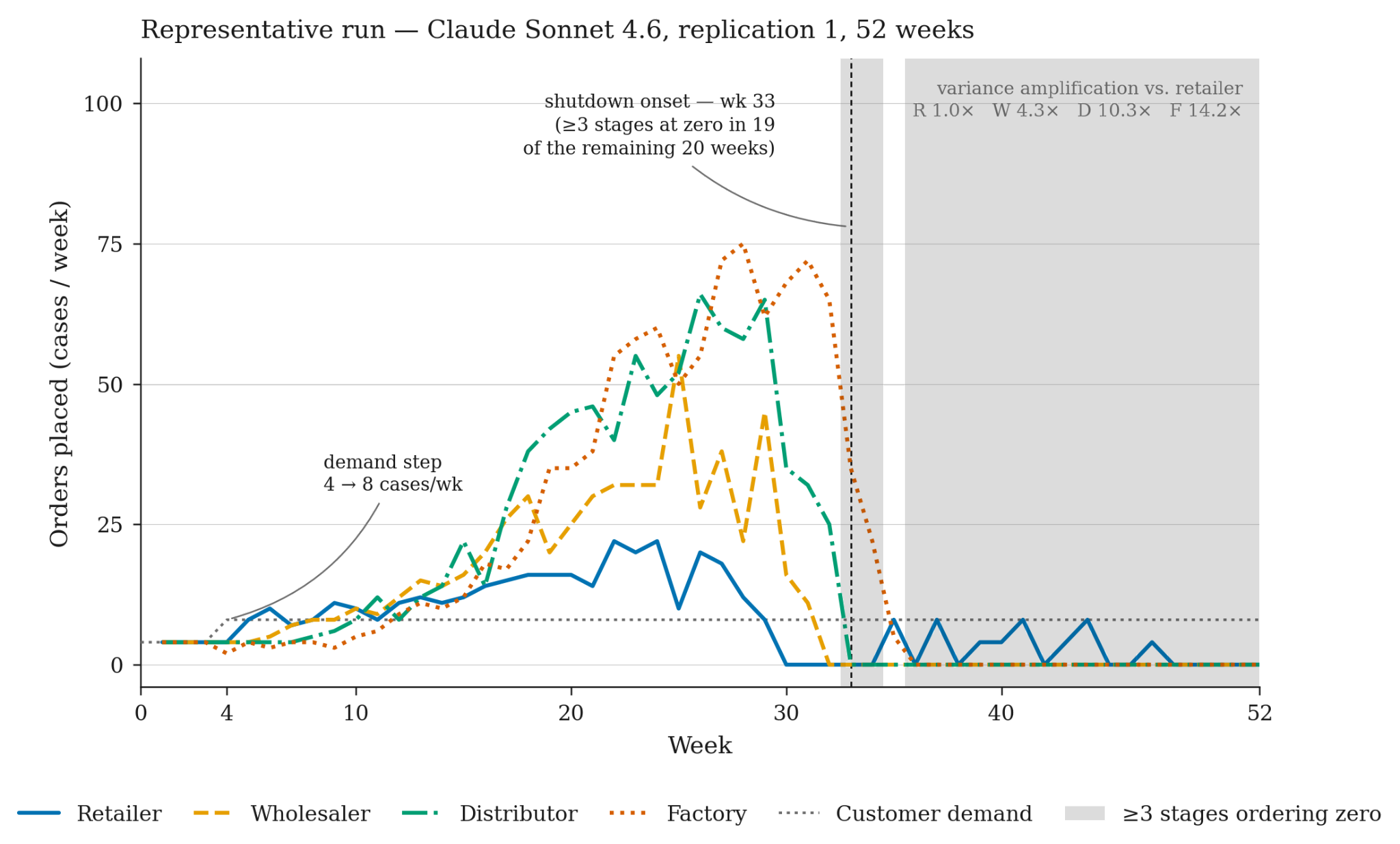}
    \caption{A representative run (Sonnet 4.6, replication 1). Weekly orders by stage over 52 weeks. Following the demand step at week 4, order variance amplifies monotonically upstream (the bullwhip effect, Finding 1). From week 33, three or more stages simultaneously place zero orders (shaded region): the coordinated rational shutdown (Finding 2), from which the system does not recover within the horizon.}
    \label{fig:rep_run}
\end{figure}

Reasoning traces during the collapse window demonstrate that this is not a cognitive failure mode in the classical sense. Agents correctly identify that they are overstocked, correctly compute that their inventory position substantially exceeds their target, and explain why they choose to place no further orders. A representative trace from Sonnet rep1, Retailer, week 30 (inventory 34 cases; backlog 4 cases; estimated future demand approximately 8 cases per week) shows the agent calculating a net inventory position of 30, an effective inventory position with pipeline of approximately 50, and a target of approximately 32. Recognizing that the system is substantially overstocked relative to demand, the agent orders zero.

The reasoning is locally correct given the agent’s perception. The pathology lies one level up: because every stage independently arrives at the same conclusion in overlapping weeks, the entire supply chain ceases ordering simultaneously, inventory accumulates upstream, and the system cannot recover within the 52-week horizon. This pattern is structurally distinct from the sustained oscillatory bullwhip observed in human players\cite{sterman1989modeling,croson2006behavioral}, who typically continue to over-correct rather than collectively halt. Documented human ordering pathologies run in the opposite direction, toward phantom ordering under scarcity\cite{sterman2015not} and coordination-risk hedging\cite{croson2014order}; coordinated rational shutdown is, in effect, their inverse. We refer to it as coordinated rational shutdown to emphasize that local rationality is the proximate cause, not local error. Any LLM-driven multi-agent system operating in a serial dependency structure with delayed feedback is a candidate for this failure mode, and we expect it to generalize beyond supply chains\cite{hammond2025multiagent}. The phenomenon is distinct from the run-to-run decision instability ("agent bullwhip") documented by Long et al\cite{long2026reliability}: coordinated rational shutdown is a within-run collective failure arising from convergent locally-correct reasoning, not stochastic decision noise.

\textbf{Finding 3: Bullwhip vocabulary does not prevent bullwhip dynamics.}

Both models spontaneously invoke the concept of the bullwhip effect in their reasoning during the buildup phase and then proceed to generate it. We observe this pattern in traces from both models, in which agents explicitly warn themselves against the failure mode, name it by its canonical term, and produce it anyway because the local incentives (large current backlog, double-cost penalty for backlog versus holding, observable supply-line shortfall) dominate the abstract warning.

The pattern recurs across the trace corpus. Both models name the failure mode they are entering, recognize it as a hazard, and produce it anyway. The presence of bullwhip-aware vocabulary in the agent’s reasoning does not constitute structural awareness of the system the agent is embedded in. This is a finding of independent interest for LLM-driven simulation: domain-knowledgeable agents inherit the dynamics of the system, not the warnings of the literature. Trace inspection that confirms an agent reasoned about a failure mode is not evidence that the agent’s behavior was structured by the warning.

\subsection{\textbf{\textbf{Robustness to Model Version}}}
The three findings hold across Sonnet 4.6 and Opus 4.6 without meaningful magnitude differences (Figure 4). Differences between Sonnet 4.6 and Opus 4.6 amplification ratios are within-model sampling variability. With five replications per model, our statistical power to detect small or moderate differences is limited; we therefore frame this as cross-model robustness in the observed magnitudes rather than as a formal demonstration of equivalence.

A secondary observation: shutdown onset differs between models. Onset is tightly clustered within each model and the two ranges do not overlap: Opus runs begin between weeks 28 and 29 (mean 28.4) and Sonnet runs between weeks 32 and 34 (mean 33.2), a difference of about five weeks (Figure 4). Final Retailer inventory is also lower in Opus runs (5 to 9 cases) than Sonnet (15 to 28 cases), suggesting Sonnet continues ordering modestly longer into the oversupply state. Reasoning-trace inspection across 416 agent calls (one full Sonnet replication and one full Opus replication) shows essentially identical reasoning structure across models. In the two inspected replications, agents compared current inventory and outstanding shipments with a desired inventory level. This resembles the inventory-adjustment reasoning described in the Beer Game literature. We did not identify a consistent qualitative difference between the two models' recorded decision rationales.

\begin{figure}[htbp]
    \centering
    \includegraphics[width=\textwidth]{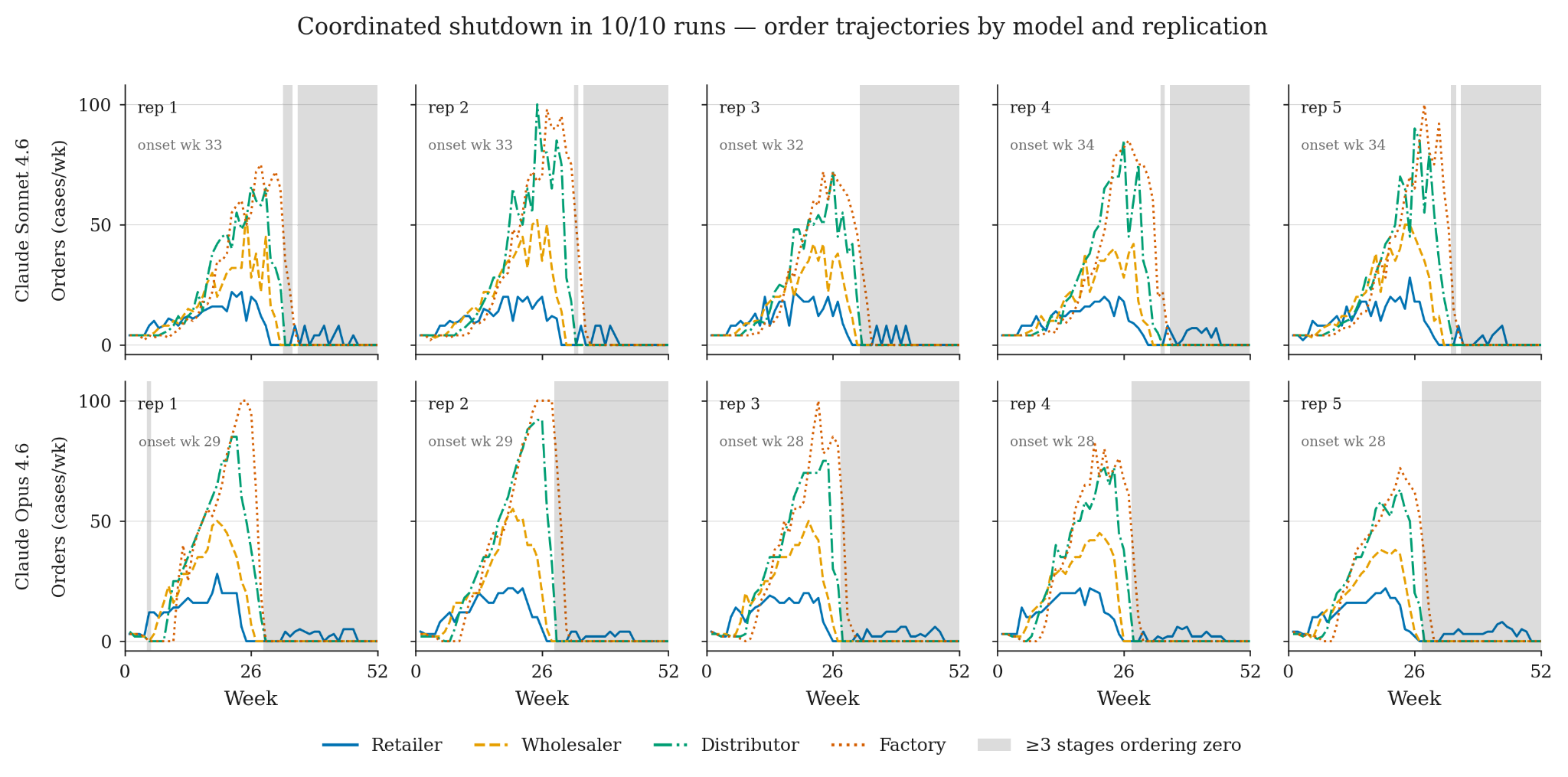}
    \caption{All ten runs. Order trajectories by stage for five replications each of Sonnet 4.6 (top row) and Opus 4.6 (bottom row). Every run reproduces upstream amplification and terminates in coordinated shutdown; the qualitative arc is invariant across replications and model versions, while shutdown onset differs between models (Opus weeks 28 to 29, Sonnet weeks 32 to 34).}
    \label{fig:all_runs}
\end{figure}

\textbf{Orders above the action ceiling.} In three of the five Opus runs, raw Factory orders exceeded the 100-case ceiling (four events in total; peaks of 105 to 110, each placed at 100). No baseline Sonnet run exceeded the ceiling. The ceiling is a parameter of Laal's action repertoire, not a rule of the published game; players in Sterman's experiments faced no explicit order cap \cite{sterman1989modeling}. The three Opus runs with capped orders had higher Factory amplification (18.24, 21.56, 20.36; mean 20.06) than the two without (14.54, 14.08; mean 14.31). With only five runs, this comparison is descriptive. Removing the ceiling would change both the orders placed and subsequent system states. The amplification ratios that would result from uncapped runs have not yet been measured. Whether orders above the cap recur under an uncapped repertoire, and how they vary across model families, are questions for future work.

\subsection{\textbf{\textbf{Does Explicit Causal Theory Change Behavior?}}}
Condition 2b tests whether explicitly supplying causal beliefs changes agent behavior. The SD model, agent roles, perception rules, feasibility gate, and simulation settings were unchanged from Condition 2. The only experimental difference was the addition of role-specific causal-belief statements to each agent's system prompt.

The beliefs describe how each agent expects orders, demand, inventory, and costs to influence its decisions. The Retailer set, reproduced in Appendix A and illustrated in Figure 5, includes five signed causal relationships. The set does not explicitly account for outstanding orders or delivery delays, consistent with the supply-line underweighting documented by Sterman (1989). The Wholesaler, Distributor, and Factory received corresponding role-specific belief blocks.

The beliefs were supplied as text and did not directly alter the SD equations or feasibility rules. This experiment therefore tests whether making these particular causal assumptions explicit changes ordering behavior. It does not establish whether other belief sets would produce the same results.

Making the theory explicit amplified the behavior the theory describes. Factory-stage variance amplification rose from 16.85 ± 4.35 to 23.22 ± 2.70 (Sonnet 4.6) and from 17.76 ± 3.37 to 22.22 ± 4.08 (Opus 4.6), with increases at every stage in both models. The two models expressed the same theory through different behavior. Sonnet replications placed far larger raw orders: 74 feasibility-gate events across all five runs (zero in the primary corpus), raw orders reaching 311 against the 100-case ceiling, first contact at median week 21. Opus replications produced almost none (one gate event across five runs) yet reached comparable factory amplification through re-patterned ordering. Sonnet's Condition 2b ratios are therefore computed over gate-clamped trajectories against a baseline Sonnet corpus in which the same cap was never triggered; in the Opus columns the gate incidence runs the other way, with the primary corpus carrying four gate events to Condition 2b's one. With five replications per cell these are observed separations, reported descriptively.

 \begin{table}[htbp]
\centering
\begin{threeparttable}
\caption{Condition 2 (minimal identity) versus Condition 2b (explicit canonical role theory), five replications per cell.}
\label{tab:condition_2b}
\begin{tabular}{lcccc}
\toprule
\textbf{Metric} & \textbf{Sonnet C2} & \textbf{Sonnet C2b} & \textbf{Opus C2} & \textbf{Opus C2b} \\
\midrule
AR Wholesaler                         & $4.59 \pm 0.78$  & $7.36 \pm 1.08$           & $4.88 \pm 0.59$           & $5.18 \pm 0.66$  \\
AR Distributor                        & $12.90 \pm 3.74$ & $20.35 \pm 2.61$          & $12.88 \pm 2.56$          & $14.03 \pm 2.69$ \\
AR Factory                            & $16.85 \pm 4.35$ & $23.22 \pm 2.70\tnote{a}$ & $17.76 \pm 3.37\tnote{b}$ & $22.22 \pm 4.08$ \\
Gate events (runs with $\ge 1$)       & 0 (0/5)          & 74 (5/5)                  & 4 (3/5)                   & 1 (1/5)          \\
Peak raw Factory order (range)        & 72--100          & 200--311                  & 72--110                   & 86--103          \\
First gate week (median)              & ---              & 21                        & 25                        & 24               \\
Shutdown runs                         & 5/5              & 5/5                       & 5/5                       & 5/5              \\
Shutdown first week, median (range)   & 33 (32--34)      & 31 (29--33)               & 28 (28--29)                & 26 (26--27)      \\
Shutdown duration, median weeks       & 19               & 22                        & 25                        & 27               \\
Belief-echo responses                 & 0/1,040          & 13/1,040                  & 0/1,040                   & 3/1,040          \\
\bottomrule
\end{tabular}
\begin{tablenotes}
\footnotesize
\item[a] Amplification ratios are computed from post-gate orders. Gate interventions may affect both the current order and subsequent simulated trajectories; uncapped counterfactual magnitudes have not been measured.
\item[b] The primary Opus corpus contains four gate events across three runs, compared with one gate event under Condition 2b. All amplification values are reported as mean $\pm$ s.d.\ across five replications per experimental cell.
\end{tablenotes}
\end{threeparttable}
\end{table}

Coordinated rational shutdown was invariant to the addition of causal beliefs: all twenty runs across all experiment cells (two model tiers x two belief conditions) terminate in the collective zero-ordering regime, with onset slightly earlier and duration slightly longer under explicit beliefs, consistent with faster inventory accumulation. Agents holding beliefs that explicitly prefer overstock to shortage accumulate more inventory sooner and still halt. The failure mode of Finding 2 arises from locally correct reasoning inside the delay structure, and explicit causal theory, even theory loaded toward continued ordering, does not prevent it.

The belief condition was nearly invisible in the traces. Verbatim or close-paraphrase echoes of the supplied beliefs appear in 13 of 1,040 Sonnet and 3 of 1,040 Opus responses, a conservative floor given the string-matching detector, and belief-framing language is essentially absent. Behavior changed at every stage while the beliefs that changed it went almost entirely uncited. This extends Finding 3 in the opposite direction: as vocabulary without structural awareness does not prevent a failure mode, behavioral change induced by explicit theory does not announce itself in reasoning text. Interventions on agent cognition must be evaluated against behavioral baselines, not read off traces.

\subsection{\textbf{\textbf{Limitations of This Validation}}}
Four limitations apply. First, all runs use two models from the same vendor, Claude Sonnet 4.6 and Claude Opus 4.6. We have not established whether the findings generalize to other foundation models. Second, the Anthropic API does not expose a deterministic sampling seed for the reported experiments. Individual runs cannot be reproduced exactly through the API, and five replications per experimental cell provide limited information about the variability of each condition. Third, proposed orders exceeded the 100-case ceiling in both experimental conditions, particularly in the Sonnet Condition 2b runs. The reported amplification ratios are calculated from orders placed after the feasibility gate was applied. The effect of removing the ceiling has not been measured. Fourth, our human-player comparisons are benchmaked against published experiments conducted under different protocols. Comparing human and LLM decision-makers under the same interface, demand process, simulation horizon, and information constraints would help determine how much of the difference in Factory amplification can be attributed to differences in decision-making.

\section{Discussion}

\subsection{\textbf{\textbf{Interpretation}}}
Section 2.6 positions Laal within the deep-agent, validated-environment quadrant. System dynamics explains how feedback structures generate behavior over time. Laal extends this approach to individual agents whose decisions affect those structures. Researchers can examine the resulting system trajectories and query the agents whose decisions contributed to them. This distinction matters for policy research, where decisions must be justified to clinicians, patients, regulators, and funders. Agreement among a thousand LLM agents may reflect patterns shared through their training rather than the causal structure of the problem being studied. An explicit SD model allows researchers to inspect the feedback assumptions underlying the simulation and examine how individual decisions interact with them. The behavior of the coupled system, however, must still be validated. Li et al. \cite{li2025simulating} argue that social simulation requires greater attention to the cognitive structure of generative agents. Condition 2b examines one part of this problem. Supplying agents with explicit role-level causal beliefs increased order-variance amplification under both tested models, although the agents rarely repeated those beliefs in their recorded decision rationales. Evaluating the effects of such changes requires examining both agent decisions and the system behavior they produce.

The two studies supplied different forms of causal knowledge and evaluated different outcomes. Aoki et al.\cite{aoki2026agents} examined whether knowledge of epidemic feedback loops improved policy decisions, while Laal tested the behavioral effects of role-specific beliefs that omitted the supply-line correction. Both demonstrate that supplying causal knowledge can change agent behavior, but neither establishes that such changes necessarily improve behavioral fidelity.

\subsection{\textbf{\textbf{Implications for LLM-driven Research Simulation}}}
The Beer Game validation produces three implications for researchers using LLM-driven multi-agent simulation. The first two are direct readings of the findings; the third is methodologically consequential and warrants particular attention.

First, LLM agents coupled to an explicit SD model can reproduce a known system-level behavior pattern. The Beer Game simulations reproduce the qualitative bullwhip reference mode, although upstream amplification exceeds published human-player benchmarks. Whether this architecture improves behavioral fidelity relative to other generative-agent approaches remains to be tested.

Second, rational local behavior produces irrational system behavior. The coordinated rational shutdown finding suggests that LLM-driven multi-agent systems are vulnerable to a specific class of system-level failure that is hard to detect from individual agent traces, because the traces look correct. Researchers using LLM agents in any serial-dependency structure should expect this failure mode and plan validations that surface it.

Third, trace inspection alone is not behavioral validation. The bullwhip-vocabulary-without-bullwhip-prevention finding implies that confirming an agent reasoned about a failure mode does not establish that the agent’s behavior was structured by the warning. Validation must be at the level of dynamics, not at the level of self-report. This has direct implications for the broader generative-agent literature, which has often relied on trace plausibility as a proxy for behavioral validity. The Beer Game runs demonstrate that domain-knowledgeable vocabulary in traces can coexist with structurally pathological behavior. Behavioral validation against reference modes, not trace inspection, is the discipline this work requires.

\subsection{\textbf{\textbf{Limitations}}}
Beyond the Beer-Game-specific limitations enumerated in Section 4.6, several general limitations apply. The present validation examines a single reference case. Further model validations are planned but are not reported here. Several Laal capabilities, including condensed context summaries and cross-role memory, were not exercised in the Beer Game and remain untested in this study. Cross-vendor LLM generalization (GPT, Gemini, open-weight families) is deferred to v2. The cost of LLM API calls constrains simulation scale; population-scale simulations with hundreds of concurrent agents over long horizons remain expensive at current per-token pricing. The agent layer inherits LLM limitations (potential hallucination, training-data bias, distributional collapse under repeated sampling); the feasibility gate mitigates, but does not eliminate, these risks. No quantitative comparison was conducted with otherwise comparable agents operating without SD coupling. Therefore, the present results do not establish the contribution of the SD model independently of the language model. In the Beer Game, agents observe quantities such as inventory, backlog, orders, and shipments that could also be generated through conventional inventory accounting. Future work will compare coupled and uncoupled agents in a simulation environment where SD-derived state shapes agents' perceptions and the consequences of their decisions. This comparison will help isolate the contribution of SD coupling to the resulting behavior.

\subsection{\textbf{\textbf{Applied Work and Future Directions}}}
Laal is also being applied to health and community research. Planned studies will extend the architecture to multi-stock models with empirical outcome data, with evaluation criteria specified before the experiments are conducted.

Further Beer Game experiments will examine additional language models, the contribution of individual agent components, ordering without an action ceiling, and alternative belief sets that account for supply-line delays or remove the directional bias of the present beliefs. We also plan to compare human and LLM decision-makers under a matched experimental protocol and make the research workbench available to collaborators without programming experience.

\section{Conclusion}
Laal addresses a recently articulated gap in computational research: the absence of validated causal structure in generative agent platforms\cite{luo2026clinical}. By coupling system dynamics models with LLM-powered agents through a bidirectional interface, Laal produces simulations that are structurally grounded (every agent action is constrained by a validated model) and narratively rich (agents express individual experience through memory, reflection, and planning). The Beer Distribution Game validation demonstrates that the architecture reproduces the qualitative reference mode of the canonical bullwhip effect, with upstream amplification exceeding published human-player means, while also surfacing an LLM-driven failure mode (coordinated rational shutdown) that appeared in all replications and both tested models. Supplying agents with explicit causal beliefs increased upstream amplification in both tested models without preventing coordinated rational shutdown. These changes were accompanied by few detectable references to the supplied beliefs in the agents' decision rationales.

The system dynamics field has long held that the model is the conversation, that the value of a model lies as much in the disciplined inquiry it forces as in the numerical outputs it produces. Laal extends this principle by adding a second voice to the conversation: the validated structure now speaks with the formal vocabulary of stocks and flows and with the narrative vocabulary of LLM-simulated individuals embedded in those structures. The two voices are coupled, and neither dominates. This is one form policy-relevant simulation can take, and Laal is a usable instance of it.

\bibliographystyle{unsrt}  
\bibliography{references}

@book{forrester1961industrial,
  author    = {Forrester, Jay W.},
  title     = {Industrial Dynamics},
  publisher = {MIT Press},
  year      = {1961},
  address   = {Cambridge, MA}
}

@book{sterman2000business,
  author    = {Sterman, John D.},
  title     = {Business Dynamics: Systems Thinking and Modeling for a Complex World},
  publisher = {Irwin McGraw-Hill},
  year      = {2000},
  address   = {Boston, MA}
}

@article{rahmandad2008heterogeneity,
  author    = {Rahmandad, Hazhir and Sterman, John},
  title     = {Heterogeneity and Network Structure in the Dynamics of Diffusion: Comparing Agent-Based and Differential Equation Models},
  journal   = {Management Science},
  volume    = {54},
  number    = {5},
  pages     = {998--1014},
  year      = {2008},
  publisher = {INFORMS}
}

@book{epstein1996growing,
  author    = {Epstein, Joshua M. and Axtell, Robert},
  title     = {Growing Artificial Societies: Social Science from the Bottom Up},
  publisher = {MIT Press},
  year      = {1996},
  address   = {Cambridge, MA}
}

@book{epstein2006generative,
  author    = {Epstein, Joshua M.},
  title     = {Generative Social Science: Studies in Agent-Based Computational Modeling},
  publisher = {Princeton University Press},
  year      = {2006},
  address   = {Princeton, NJ}
}

@inproceedings{park2023generative,
  author    = {Park, Joon Sung and O'Brien, Joseph C. and Cai, Carrie J. and Morris, Meredith Ringel and Liang, Percy and Bernstein, Michael S.},
  title     = {Generative Agents: Interactive Simulacra of Human Behavior},
  booktitle = {Proceedings of the 36th Annual ACM Symposium on User Interface Software and Technology (UIST '23)},
  pages     = {1--22},
  year      = {2023},
  publisher = {ACM}
}

@article{argyle2023out,
  author    = {Argyle, Lisa P. and Busby, Ethan C. and Fulda, Nancy and Gubler, Joshua R. and Rytting, Christopher and Wingate, David},
  title     = {Out of One, Many: Using Language Models to Simulate Human Samples},
  journal   = {Political Analysis},
  volume    = {31},
  number    = {3},
  pages     = {337--351},
  year      = {2023},
  publisher = {Cambridge University Press}
}

@techreport{horton2023large,
  author      = {Horton, John J.},
  title       = {Large Language Models as Simulated Economic Agents: What Can We Learn from Homo Silicus?},
  institution = {National Bureau of Economic Research},
  type        = {Working Paper},
  number      = {31122},
  year        = {2023}
}

@inproceedings{aher2023using,
  author    = {Aher, Gati and Arriaga, Rosa I. and Kalai, Adam Tauman},
  title     = {Using Large Language Models to Simulate Multiple Humans and Replicate Human Subject Studies},
  booktitle = {Proceedings of the 40th International Conference on Machine Learning (ICML 2023)},
  pages     = {337--371},
  year      = {2023},
  publisher = {PMLR}
}

@article{dillion2023can,
  author    = {Dillion, Danica and Tandon, Niket and Gu, Yining and Gray, Kurt},
  title     = {Can {AI} Language Models Replace Human Participants?},
  journal   = {Trends in Cognitive Sciences},
  volume    = {27},
  number    = {7},
  pages     = {597--600},
  year      = {2023},
  publisher = {Elsevier}
}

@article{yang2024oasis,
  author  = {Yang, Zhao and others},
  title   = {{OASIS}: Open Agent Social Interaction Simulations with One Million Agents},
  journal = {arXiv preprint arXiv:2411.11581},
  year    = {2024}
}

@article{piao2025agentsociety,
  author  = {Piao, Jinghua and others},
  title   = {{AgentSociety}: Large-Scale Simulation of {LLM}-Driven Generative Agents},
  journal = {arXiv preprint arXiv:2501.13454},
  year    = {2025}
}

@article{guan2026modeling,
  author  = {Guan, X. and others},
  title   = {Modeling Earth-Scale Human-Like Societies with One Billion Agents},
  journal = {arXiv preprint arXiv:2506.12078},
  year    = {2026}
}

@article{luo2026clinical,
  author    = {Luo, L. and Kim, S. E. and Zhang, X. and Kenia, R. and Acosta, J. N. and Kernbach, J. M. and Nathanson, L. A. and Haimovich, A. D. and Goh, E. and Chen, J. H. and Shah, N. H. and Kim, D. A. and Topol, E. J. and Rajpurkar, P.},
  title     = {A Clinical Environment Simulator for Dynamic {AI} Evaluation},
  journal   = {Nature Medicine},
  volume    = {32},
  pages     = {820--827},
  year      = {2026},
  publisher = {Nature Publishing Group}
}

@article{homer2006system,
  author    = {Homer, Jack B. and Hirsch, Gary B.},
  title     = {System Dynamics Modeling for Public Health: Background and Opportunities},
  journal   = {American Journal of Public Health},
  volume    = {96},
  number    = {3},
  pages     = {452--458},
  year      = {2006},
  publisher = {American Public Health Association}
}

@article{jones2006understanding,
  author    = {Jones, Andrew P. and Homer, Jack B. and Murphy, David L. and Essien, Joyce D. K. and Milstein, Bobby and Seville, Don A.},
  title     = {Understanding Diabetes Population Dynamics Through Simulation Modeling and Experimentation},
  journal   = {American Journal of Public Health},
  volume    = {96},
  number    = {3},
  pages     = {488--494},
  year      = {2006},
  publisher = {American Public Health Association}
}

@article{apostolopoulos2018moving,
  author    = {Apostolopoulos, Yiannis and Lemke, Michael K. and Barry, Adam E. and Lich, Kristen Hassmiller},
  title     = {Moving Alcohol Prevention Research Forward---{Part I}: Introducing a Complex Systems Paradigm},
  journal   = {Addiction},
  volume    = {113},
  number    = {2},
  pages     = {353--362},
  year      = {2018},
  publisher = {Wiley}
}

@article{gerritsen2020community,
  author    = {Gerritsen, Sarah and Harr{\'{e}}, Sara and Rees, David and others},
  title     = {Community Group Model Building as a Method for Engaging Participants and Mobilising Action in Public Health},
  journal   = {International Journal of Environmental Research and Public Health},
  volume    = {17},
  number    = {10},
  pages     = {3457},
  year      = {2020},
  publisher = {MDPI}
}

@book{hovmand2014community,
  author    = {Hovmand, Peter S.},
  title     = {Community Based System Dynamics},
  publisher = {Springer},
  year      = {2014},
  address   = {New York, NY}
}

@article{forrester1980tests,
  author  = {Forrester, Jay W. and Senge, Peter M.},
  title   = {Tests for Building Confidence in System Dynamics Models},
  journal = {TIMS Studies in the Management Sciences},
  volume  = {14},
  pages   = {209--228},
  year    = {1980}
}

@article{barlas1996formal,
  author    = {Barlas, Yaman},
  title     = {Formal Aspects of Model Validity and Validation in System Dynamics},
  journal   = {System Dynamics Review},
  volume    = {12},
  number    = {3},
  pages     = {183--210},
  year      = {1996},
  publisher = {Wiley}
}

@article{ji2023survey,
  author    = {Ji, Ziwei and Lee, Nayeon and Frieske, Rita and Yu, Tiezheng and Su, Dan and Xu, Yan and Ishii, Etsuko and Bang, Yejin and Madotto, Andrea and Fung, Pascale},
  title     = {Survey of Hallucination in Natural Language Generation},
  journal   = {ACM Computing Surveys},
  volume    = {55},
  number    = {12},
  pages     = {1--38},
  year      = {2023},
  publisher = {ACM}
}

@article{shanahan2023role,
  author    = {Shanahan, Murray and McDonell, Kyle and Reynolds, Laria},
  title     = {Role Play with Large Language Models},
  journal   = {Nature},
  volume    = {623},
  pages     = {493--498},
  year      = {2023},
  publisher = {Nature Publishing Group}
}

@article{sterman1989modeling,
  author    = {Sterman, John D.},
  title     = {Modeling Managerial Behavior: Misperceptions of Feedback in a Dynamic Decision-Making Experiment},
  journal   = {Management Science},
  volume    = {35},
  number    = {3},
  pages     = {321--339},
  year      = {1989},
  publisher = {INFORMS}
}

@article{lee1997information,
  author    = {Lee, Hau L. and Padmanabhan, V. and Whang, Seungjin},
  title     = {Information Distortion in a Supply Chain: The Bullwhip Effect},
  journal   = {Management Science},
  volume    = {43},
  number    = {4},
  pages     = {546--558},
  year      = {1997},
  publisher = {INFORMS}
}

@article{croson2006behavioral,
  author    = {Croson, Rachel and Donohue, Karen},
  title     = {Behavioral Causes of the Bullwhip Effect and the Observed Value of Inventory Information},
  journal   = {Management Science},
  volume    = {52},
  number    = {3},
  pages     = {323--336},
  year      = {2006},
  publisher = {INFORMS}
}

@inproceedings{klu2023sdgym,
  author    = {Klu, Delali and Sethi, Ankur and Passey, Devansh and Martin, Jr., Donald},
  title     = {{SDGym}: Low-Code Reinforcement Learning Environments Using System Dynamics Models},
  booktitle = {Proceedings of the 41st International Conference of the System Dynamics Society},
  year      = {2023}
}

@article{martin2020participatory,
  author  = {Martin, Jr., Donald and Prabhakaran, Vinodkumar and Kuhlberg, Jill and Smart, Andrew and Isaac, William S.},
  title   = {Participatory Problem Formulation for Fairer Machine Learning Through Community Based System Dynamics},
  journal = {arXiv preprint arXiv:2005.07572},
  year    = {2020}
}

@article{kuhlberg2023advancing,
  author  = {Kuhlberg, Jill A. and Headen, Irene and Ballard, Ellis A. and Martin, Jr., Donald},
  title   = {Advancing Community Engaged Approaches to Identifying Structural Drivers of Racial Bias in Health Diagnostic Algorithms},
  journal = {arXiv preprint arXiv:2305.13485},
  year    = {2023}
}

@article{ghaffarzadegan2024generative,
  author    = {Ghaffarzadegan, Navid and Majumdar, Aritra and Williams, Ryan and Hosseinichimeh, Neda},
  title     = {Generative Agent-Based Modeling: An Introduction and Tutorial},
  journal   = {System Dynamics Review},
  volume    = {40},
  number    = {1},
  pages     = {e1761},
  year      = {2024},
  publisher = {Wiley}
}

@article{swinerd2012design,
  author    = {Swinerd, Chris and McNaught, Ken R.},
  title     = {Design Classes for Hybrid Simulations Involving Agent-Based and System Dynamics Models},
  journal   = {Simulation Modelling Practice and Theory},
  volume    = {25},
  pages     = {118--133},
  year      = {2012},
  publisher = {Elsevier}
}

@article{oroojlooyjadid2022deep,
  author    = {Oroojlooyjadid, Afshin and Nazari, MohammadReza and Snyder, Lawrence V. and Tak{\'{a}}{\v{c}}, Martin},
  title     = {A Deep {Q}-Network for the Beer Game: Deep Reinforcement Learning for Inventory Optimization},
  journal   = {Manufacturing \& Service Operations Management},
  volume    = {24},
  number    = {1},
  pages     = {285--304},
  year      = {2022},
  publisher = {INFORMS}
}

@article{long2026reliability,
  author  = {Long, C. X. and Simchi-Levi, David and Zhu, F. and Su, H. and Calmon, A. P. and Calmon, F. P.},
  title   = {Reliability and Effectiveness of Autonomous {AI} Agents in Supply Chain Management},
  journal = {arXiv preprint arXiv:2605.17036},
  year    = {2026}
}

@article{park2024generative,
  author  = {Park, Joon Sung and Zou, Carolyn Q. and Shaw, Aaron and Hill, Benjamin Mako and Cai, Carrie and Morris, Meredith Ringel and Willer, Robb and Liang, Percy and Bernstein, Michael S.},
  title   = {Generative Agent Simulations of 1,000 People},
  journal = {arXiv preprint arXiv:2411.10109},
  year    = {2024}
}

@misc{anthropic2026claude,
  author       = {{Anthropic}},
  title        = {Claude Sonnet 4.6 and Claude Opus 4.6 Model Documentation},
  year         = {2026},
  howpublished = {\url{https://docs.anthropic.com}}
}

@article{sterman2015not,
  author    = {Sterman, John D. and Dogan, Gokhan},
  title     = {``{I}'m Not Hoarding, {I}'m Just Stocking Up Before the Hoarders Get Here'': Behavioral Causes of Phantom Ordering in Supply Chains},
  journal   = {Journal of Operations Management},
  volume    = {39--40},
  pages     = {6--22},
  year      = {2015},
  publisher = {Elsevier}
}

@article{croson2014order,
  author    = {Croson, Rachel and Donohue, Karen and Katok, Elena and Sterman, John},
  title     = {Order Stability in Supply Chains: Coordination Risk and the Role of Coordination Stock},
  journal   = {Production and Operations Management},
  volume    = {23},
  number    = {2},
  pages     = {176--196},
  year      = {2014},
  publisher = {Wiley}
}

@techreport{hammond2025multiagent,
  author      = {Hammond, Lewis and others},
  title       = {Multi-Agent Risks from Advanced {AI}},
  institution = {Cooperative AI Foundation},
  year        = {2025}
}

@article{kleiman2025simulation,
  author  = {Kleiman, J. and Frank, K. and Voyles, J. and Campagna, S.},
  title   = {Simulation Agent: A Framework for Integrating Simulation and Large Language Models for Enhanced Decision-Making},
  journal = {arXiv preprint arXiv:2505.13761},
  year    = {2025}
}

@article{li2025simulating,
  author  = {Li, C. J. and Wu, J. and Mo, Z. and others},
  title   = {Simulating Society Requires Simulating Thought},
  journal = {arXiv preprint arXiv:2506.06958},
  year    = {2025}
}

@misc{aoki2026agents,
  author        = {Aoki, Goshi and Ghaffarzadegan, Navid},
  title         = {{AI} Agents as Policymakers in Simulated Epidemics},
  year          = {2026},
  eprint        = {2601.04245},
  archivePrefix = {arXiv},
  url           = {https://arxiv.org/abs/2601.04245}
}

@inproceedings{strohhecker2026llm,
  author    = {Strohhecker, Jürgen and Leyer, Michael},
  title     = {Do {LLM}-based {AI} Agents Missteer Accumulation Processes Like Humans?},
  booktitle = {Proceedings of the 2026 International System Dynamics Conference},
  year      = {2026},
  note      = {Conference abstract},
  url       = {https://proceedings.systemdynamics.org/2026/abstracts/1392.html}
}

@book{kim1994systems,
  author    = {Kim, Daniel H.},
  title     = {Systems Thinking Tools: A User's Reference Guide},
  publisher = {Pegasus Communications},
  year      = {1994}
}

\newpage
\section*{Appendix A }

\appendix
\section{Retailer Agent Causal Beliefs and Provenance}
\label{app:retailer_beliefs}

Appendix A reproduces the causal-belief block supplied to the Retailer agent in Condition 2b. The text is reproduced from the frozen Condition 2b specification (\texttt{validations/beer\_game/condition\_2b/BELIEFS\_METHOD.md}) in the validation archive (see Code and Data Availability). The same file contains the belief blocks for the Wholesaler, Distributor, and Factory.

Condition 2b was constructed by appending the appropriate belief block, preceded by two newline characters, to each role's Condition 2 system prompt. The SD model, parameters, perception pipeline, user prompts, feasibility gate, sampling temperature, simulation horizon, and LLM versions were unchanged.

\subsection{Retailer beliefs as rendered in the prompt}

The following block was supplied to the Retailer agent:

\begin{quote}
\ttfamily\small
Your beliefs about how the world works:\\
- When I place a larger order with the Wholesaler, more beer comes back to me. (orders\_placed\_upstream increases shipments\_received)\\
- When my inventory sits below where I want it, I order the gap. (inventory\_shortfall increases order\_quantity)\\
- What customers bought from me this week is my best read on what they will buy next week. (customer\_demand increases expected\_demand)\\
- The more cases I keep on the shelf, the less often I have to turn a customer away. (inventory\_on\_hand decreases stockout\_risk)\\
- An order I cannot fill costs me a dollar a week against fifty cents to hold a case, so running short hurts twice as much as running long. (backlog increases total\_cost)
\end{quote}

Each belief contains a first-person statement followed by a signed causal relationship in parentheses. The relationship identifies the cause, the direction of influence, and the affected variable. These are beliefs supplied to the agent, not statements that all five relationships fully describe the actual Beer Game dynamics. The provenance field, \texttt{source = "synthetic role derivation"}, is retained in the experimental record but is not rendered into the agent prompt.

\begin{figure}[htbp]
    \centering
    \includegraphics[width=0.92\textwidth]{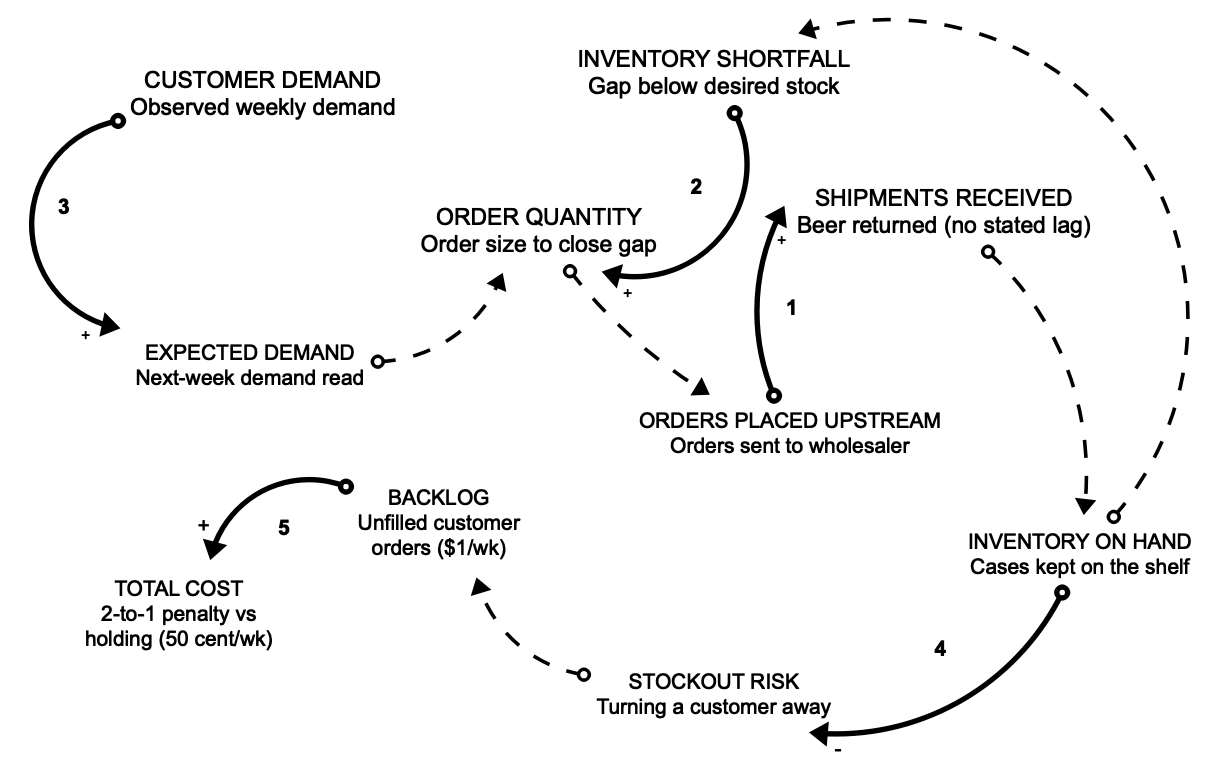}
    \caption{Retailer agent causal-belief representation used in Condition 2b. Solid numbered arrows represent the five signed causal relationships included in the agent's system prompt. Dashed arrows are additional conceptual connections used to organize the diagram and were not supplied to the agent. The figure is a visualization of the supplied beliefs, not an executable causal loop or stock-flow model.}
    \label{fig:retailer_cld}
\end{figure}

\subsection{Provenance}

The five Retailer beliefs were derived from the published description of the Beer Game and its decision-making structure. Sterman~\cite{sterman1989modeling} provides the role definitions, information constraints, and estimated human ordering heuristic. Sterman~\cite{sterman2000business} (Chapter 17) describes the supply-chain structure and delays. The holding and backlog costs were already included in the Condition 2 role instructions.

No Condition 2 reasoning trace or simulation outcome was used to construct the beliefs. The belief set was finalized before the Condition 2b replications were run and was not modified afterward.

\begin{table}[htbp]
\centering
\footnotesize
\caption{Derivation of the five Retailer causal beliefs.}
\label{tab:retailer_belief_derivation}
\begin{tabular}{cp{3.6cm}cp{5.4cm}p{3.8cm}}
\toprule
\textbf{\#} & \textbf{Causal claim} & \textbf{Polarity} & \textbf{Basis in the published literature} & \textbf{What the belief omits} \\
\midrule
1 & \texttt{orders\_placed\_upstream} increases \texttt{shipments\_received} & $+$ & Larger orders are expected to produce larger subsequent shipments. Sterman~\cite{sterman1989modeling} documented how players misperceive feedback and delays in this relationship. The belief represents the agent's expectation, not a guaranteed shipment response. & No explicit delivery delay or upstream supply constraint. \\[4pt]
2 & \texttt{inventory\_shortfall} increases \texttt{order\_quantity} & $+$ & The belief reflects inventory-gap adjustment. Sterman~\cite{sterman1989modeling} found that human players tended to underweight the supply line when ordering (estimated supply-line adjustment coefficient $\approx 0.34$). The supplied belief simplifies this tendency by omitting the supply-line correction entirely. & No explicit accounting for outstanding orders or goods in transit. \\[4pt]
3 & \texttt{customer\_demand} increases \texttt{expected\_demand} & $+$ & The Retailer observes customer demand and uses the latest observation to estimate future demand. The other supply-chain roles receive orders from downstream firms rather than directly from customers. & No smoothing or trend extrapolation. \\[4pt]
4 & \texttt{inventory\_on\_hand} decreases \texttt{stockout\_risk} & $-$ & More inventory reduces the likelihood that available stock will be insufficient to meet customer orders. This is the only negative-polarity relationship in the Retailer belief set. & No explicit holding-cost tradeoff within this belief. \\[4pt]
5 & \texttt{backlog} increases \texttt{total\_cost} & $+$ & The published game assigns a backlog cost of \$1.00 per case per week and an inventory holding cost of \$0.50. The same rates appear in the Condition 2 prompts, so this belief does not add new payoff information. & No new cost parameters or incentives relative to Condition 2. \\
\bottomrule
\end{tabular}
\end{table}

\paragraph{Direction of the belief set.} The five beliefs emphasize inventory shortfalls, ordering responses, expected demand, and the higher cost of backlog relative to holding inventory. The set does not include an explicit supply-line correction or a representation of delivery delays. This omission is consistent with the tendency to underweight the supply line documented by Sterman~\cite{sterman1989modeling}, although the published findings do not imply that all human players ignored it completely.

Condition 2b therefore tests what happens when this particular role-level theory is made explicit. It does not test whether causal beliefs in general improve agent behavior. Direction-neutral and supply-line-aware belief sets are reserved for future experimental conditions.

\subsection{Verification}

We checked prompt equivalence using a suite of 19 assertions against the frozen Condition 2 trace corpus. The corpus contains 2,080 agent-call records across ten runs, with one distinct system prompt for each of the four roles.

The tests check that default agent profiles reproduce the corresponding baseline prompts, that explicitly empty belief lists leave those prompts unchanged, and that each Condition 2b system prompt consists of the baseline prompt followed by the supplied belief block. Additional assertions check the formatting of individual belief statements, the permitted polarity values ($+1$ and $-1$), and the requirement that each role contain four to six well-formed beliefs to verify the intended prompt change against the stored baseline records.

\paragraph{Belief echoes.} We used a conservative string-matching procedure to identify responses containing verbatim statements or close paraphrases of the supplied belief narratives. Across all four roles in Condition 2b, detectable echoes appeared in 13 of 1,040 Sonnet 4.6 responses and 3 of 1,040 Opus 4.6 responses (Table~\ref{tab:condition_2b}).

These counts represent textual echoes detected by the specified procedure, not every instance in which the beliefs may have influenced a decision. The low echo frequency is therefore interpreted alongside the observed changes in ordering behavior rather than as evidence that the agents did not use the supplied beliefs.

\end{document}